\documentclass[a4paper,11pt,duplex]{cas-sc}
\usepackage{latexsym,amssymb,amsmath,lscape,color}
\usepackage[]{a4}

\begin{document}

\newcounter{defcount}[section]
\newcounter{asscount}[section]
\newcounter{algcount}[section]
\newcounter{corcount}[section]
\newtheorem{theorem}{{\bf \indent Theorem}}
\newtheorem{proposition}{{\bf \indent Proposition}}[section]
\newtheorem{algorithm}{{\bf \indent Algorithm}}[section]
\newtheorem{assumption}{{\bf \indent Assumption}}[section]
\newtheorem{definition}{{\bf \indent Definition}}[section]
\newtheorem{corollary}{{\bf \indent Corollary}}[section]
\pagestyle{myheadings}
\markright{\today}

\begin{center}
	{\bf Augmenting Fisher's decision tree}
\end{center}

\begin{center}
			 C.J. Price,\footnote{Mathematics and Statistics, 
			University of Canterbury, 
			Christchurch, New Zealand.  Corresponding author:
			({\tt c.price@math.canterbury.ac.nz}). } B.L. Robertson$,^1$
		D.C. Wickramarachchi\footnote{Statistics, University of Sri Jayewardenepura, Sri Lanka.}  \\
	J.A. Brown$,^1$ K.A.D.B.S. Karunasena$,^2$
	T. McDonald,\footnote{McDonald Data Sciences, Laramie, Wyoming, USA.} M. Reale$^1$
\end{center}

\begin{quote}
{\bf Abstract:} Fisher's decision tree is altered to explicitly handle
singular matrices by using a least squares direction and its residual. 
Numerical testing shows a statistically
significant improvement.   An extension to multiple classes is proposed and shown
to be effective. 
\end{quote}


\section{Introduction}  

Fisher's decision tree~\cite{Fisher} uses Fisher's linear discriminant to
construct a binary tree for two class classification problems.   A small 
number of multiclass problems are looked at in~\cite{Fisher} by comparing 
classes with each other on a one versus one basis.   Herein we examine
a two-ing rule that extends Fisher's tree to many classes.   We also 
show the Fisher split yields a second prospective normal for a splitting 
hyperplane when the within classes variance matrix is singular.  
Information about decision trees in general can be found in the 
surveys~\cite{Costa23} and~\cite{Canetes21}, and the references therein.    

The classification problem looked at here assumes a data set of the form
$$
(x_i,y_i) \;\;\;\;\;\;\; i = 1,\ldots,N
$$
where the features are $x_i \in \mathbb{R}^p$ and responses 
$y_i \in \{1,\ldots,C\}$ for all $i = 1,\ldots,N$.
Here $C$ is the number of classes and $p$ is the dimension of the 
feature space $\mathbb{R}^p$.

\section{Fisher's decision tree} 

The two class Fisher's decision tree is constructed greedily from hyperplanes generated
using Fisher's linear discriminant.   The construction begins with a root node containing
all data.   A splitting hyperplane is used to separate the data at a (parent) node into two subsets
corresponding to two child nodes.   The process is repeated until every node in the tree is
marked as a terminal node (or leaf).

For two classes, the normal of each splitting hyperplane used in Fisher's tree is chosen by maximizing the following ratio
\begin{equation}   \label{ratio}
\rho = \frac{w^T d  d^T w}{w^T S w}
\end{equation}   
where $d = \mu_2 - \mu_1$ and $S = V_1 + V_2$ where $\mu_i$ and $V_i$ are the
mean and variance matrix for class $i$.   When $S^{-1}$ exists, a $w$ which maximizes $\rho$ satisfies
\begin{equation}   \label{F1}
S w = d
\end{equation}   
As the tree is formed, the number of data points at each node gets steadily less.
Once the number of data points at a node becomes sufficiently low, a singular $S$ 
becomes inevitable, and~(\ref{F1}) might not have a solution.   Instead we generate
the shortest least squares solution by applying conjugate gradients to the
quadratic $\| S w - d \|^2$ starting with the initial point $w = 0$.    
This gives $w$ as the shortest least squares solution.  The splitting hyperplane is
$w^T x = b$.   
Both~\cite{LiSweigart} and~\cite{Yildiz} use an explicit formula derived from Gaussian distributions
for the intercept $b$ of the splitting hyperplane.   An alternative~\cite{Fisher} is to sweep through
all possible splits, choosing that which gives the greatest inprovement in entropy.   Herein we use
this approach with the Gini impurity.

\subsubsection*{A singular $S$}

A standard approach~\cite{Friedman} to solving~(\ref{F1}) when $S$ is singular is regularization via
\begin{equation}   \label{alpha}
(S + \alpha I) w = d \;\;\;\;\;\;\;\; \alpha > 0
\end{equation}
although choosing $\alpha$ can be problematic~\cite{Ouyang}.  

Alternative approaches to a singular $S$ include using principal component analysis to remove the subspace spanned
by the eigenvectors of $S$ corresponding to small eigenvalues, and then applying LDA to its 
orthogonal complement~\cite{KimLoh,Yildiz}.   The approach taken by~\cite{KimLoh} is similar,
but the eigenpairs of the correlation matrix $R$ are used as this removes scaling issues.
In contrast~\cite{LiSweigart} deal with singular
$S$ matrices by selecting fewer features with which to form the split.

Our approach is to use the least squares solution to~(\ref{F1}) when $S$ is singular.
This furnishes a second direction of interest: the residual vector $r = d - Sw$.   We
show that this direction can be profitably used to replace $w$ in some instances, leading
to improvements in accuracy.   In the case when only two classes are present at a node,
a non-zero residual direction provides a perfect split between them. 

\subsubsection*{Invariance of Fisher linear discriminant}

Scale data by arbitrary invertible matrix $A$.   Here primed quantities correspond to scaled
data points $x^{\prime} = A x$, unprimed to original data points $x$.   The corresponding
quantities to $S$ and $d$ are $S^\prime = A S A^T$ and $d^\prime = Ad$.
Fisher discriminant vector $w^\prime$ is determined by
$$
S^\prime w^\prime = d^\prime \;\;\;\;\;\; \Rightarrow \;\;\;\;\;\; S A^T w^{\prime} = d 
$$
since $A$ is invertible.  This gives 
$$
A^T w^{\prime} = S^{-1} d = w
$$
Hence the splitting hyperplane $w^T x = b$ for a data point $x = A^{-1} x^\prime$ is
$$
w^T x = \left( A^T w^{\prime} \right)^T A^{-1} x^{\prime} 
= \left( w^{\prime} \right)^T A A^{-1} x^{\prime} 
= \left( w^{\prime} \right)^T x^{\prime} = b
$$
The Fisher split is invariant, provided $S$ is invertible.
This invariance disappears when $S$ is singular.  The least squares solution $w^\prime$ minimizes 
$$
\|d^\prime - S^\prime w^\prime\|^2 = \left\| A \left( d - S w \right) \right\|^2
$$
where $w = A^T w^\prime$.   In general this corresponding $w$ does not minimize $\|d - Sw\|^2$.
Hence the direction $w$ depends on the scaling matrix $A$, and so does the residual $r$.

This raises the question of which scaling to use.   Following~\cite{KimLoh} we use diagonal
scaling to make the variance of the data along each feature coordinate equal to one.
This removes the effect of choice of units of measurement for the features, but leaves
the correlations between features unchanged. 

It is noted that the regularization in~(\ref{alpha}) is also not scale invariant.

\section{The two-ing rule}

For multiple classes at each node we must group the classes into two superclasses
in order to calculate the {\sc fisher-res} split.   This is done via the "maximum moment"
approach.   Let $\mu_j$ and $n_j$ be the mean and number of data points of class $j$
at the node to be split.   Choose $m \in \{1,\ldots,C\}$ to maximize $n_j \|\mu_j - \mu\|$ where $\mu$ is
the mean of all data points at the node.   Using $v = \mu_m - \mu$, class $j$ is 
put in the first superclass if $v^T (\mu_j - \mu) \ge 0$ and the second superclass otherwise.
If $\mu_m - \mu = 0$ a random unit vector is chosen for $v$.
If this does not yield two non-empty superclasses, a random unit vector is chosen
for the Fisher direction $w$.

\section{Constructing the tree}

First the data is scaled so that the data has variance of one along each feature axis. 
If this is not done, the residuals used as hyperplane
normals would be directly affected by changes in the units each feature is expressed in.

The tree was then formed iteratively in a greedy fashion.   At each node the data points
at that node are grouped into two superclasses, and the Fisher split $w$ calculated along
with the residual vector $r$, if $\|r\|$ is not negligible.   For $w$ the quantities $w^Tx_i$
are calculated, sorted, and then the value $b$ chosen to give the splitting hyperplane
$w^T x  = b$ which yields the greatest reduction in Gini impurity.   If $r$ is used, 
this process is repeated with $r$.  Whichever of the two hyperplanes gives the
greatest reduction in Gini impurity is used as the splitting hyperplane.   

Data points from the parent node which satisfy $w^T x \le b$ form one child node, all remaining
points form the other child node.  The process continues until every node either contains
only one class, has not more than three members, or can not be split.   The latter occurs
for example, when data points from several classes lie at exactly the same place in~$\mathbb{R}^p$.
Nodes which are not split are terminal nodes, or leaves.

The tree size was determined by five fold cross validation.   Each set of four folds was bootstrapped
to yield a data set the same size as the original set.   A tree was constructed on the bootstrapped
data, with the out of bag data used for pruning. 
The first step in pruning was to repeatedly combine one pair of leaves at a time to yield a 
sequence of sub-trees.   Each such pair
of leaves was chosen to have a common parent, and to lead to the least increase in misclassification 
error after the collapse.    Each sequence of sub-trees is indexed by the number of leaves $\ell$
(hereafter tree size), with
the initial tree used for all values of $\ell$ greater than the size of the initial tree. 

The classification accuracy of each sub-tree is defined as the percentage of out of bag data correctly
classified by the sub-tree.  The smallest
tree size yielding the highest sum of accuracies over the five bootstrapped runs was chosen 
as the final tree size.   This final tree was grown on the entire data set, and pruned back to
its chosen size.

\section{Experimental results and discussion}

In order to assess the accuracy of a tree, the testing data must be independent of
the data used to construct the tree via training and pruning.  Each type of tree was tested via 
ten runs of $5$-fold cross validation.   For each run five folds were chosen randomly.
Each fold was used for testing in turn, with the remaining 
four used to scale, train and prune the tree to be tested as described in the previous section. 
The classification accuracy of each tree is the percentage of test data correctly classified. 
These accuracies are averaged across all five folds and all ten runs, giving the reported accuracy.   
Similarly the average tree size is the average number of leaves of the 50 final trees. 

\begin{table}
\begin{center}
\caption{\it A comparison between Fisher's decision tree using standard and least squares regularization on 
	problems with two classes.   }             \label{T:two}		
\begin{tabular}{rccccccc}   \hline
\multicolumn{4}{c}{$\;$} & \multicolumn{2}{c}{{\sc fisher-res}}  & \multicolumn{2}{c}{{\sc fisher}}   \\   
   &  Data Set            & $p$ & $N$  &  Accuracy          &    Size &   Accuracy         &    Size   \\    \hline   
 1 & Boston Housing      & 13  & 506   & ${\bf 85.7\pm1.2}$ & $6.3$   & $85.5\pm1.0$       & $4.7$         \\     
 2 & Wisc. breast cancer &  9  & 683   & ${\bf 97.0\pm0.3}$ & $2.2$   & $96.7\pm0.3$       & $2.1$  \\     
 3 & Australian credit   & 14  & 690   & ${\bf 86.5\pm0.7}$ & $2.6$   & $86.3\pm0.6$       & $2.5$  \\     
 4 & Pima Indian         &  8  & 768   & ${\bf 75.0\pm0.9}$ & $3.6$   & $74.9\pm1.3$       & $3.3$  \\     
 5 & QSAR Biodeg.        & 41  & 1055  & ${\bf 86.1\pm0.6}$ & $3.3$   & $85.8\pm0.6$       & $2.8$  \\     
 6 & Spambase            & 57  & 4601  & ${\bf 92.5\pm0.2}$ & $6.2$   & $92.4\pm0.4$       & $6.5$  \\     
 7 & Heart statlog       & 13  & 270   & ${\bf 82.8\pm1.4}$ & $2.2$   & $82.7\pm1.2$       & $2.3$  \\     
 8 & BUPA                &  6  & 345   & ${\bf 68.2\pm1.9}$ & $4.9$   & $68.1\pm2.1$       & $4.8$  \\     
 9 & Sonar               & 60  & 208   & $72.7\pm2.5$       & $3.1$   & ${\bf 73.3\pm2.3}$ & $2.2$  \\     
10 & Ionosphere          & 34  & 351   & ${\bf 89.1\pm1.6}$ & $3.3$   & $87.7\pm0.9$       & $2.9$  \\     
11 & Banknote            &  4  & 1372  & ${\bf 99.7\pm0.2}$ & $5.3$   & $99.6\pm0.2$       & $5.7$  \\     
12 & Parkinsons          & 22  & 195   & ${\bf 86.5\pm1.8}$ & $4.6$   & $86.0\pm1.8$       & $3.4$  \\ 
\hline    
\end{tabular}
\end{center}
\end{table}

Two sets of tests were performed on 26 problems from the UCI repository~\cite{UCI}.   
The first compared the new splitting strategy with maximum moment two-ing (hereafter {\sc fisher-res}) 
with the standard {\sc fisher} split on 12 two class problems.   
The standard {\sc fisher} split was regularized according to~(\ref{alpha}) with $\alpha = 10^{-6}$
to avoid linear algebra errors.   
The two classes for the Boston Housing problem were given by
house prices $y$ (in thousands) satisfying $y \le 21$ and $y > 21$.   The three classes for problem~21
were $y \le 17$, $y \in (17,26]$ and $y > 26$.

Results are listed in Table~\ref{T:two}, with size referring to the
number of leaves.  The Friedman test shows the null hypothesis that both split types are comparable 
is rejected at the 1\% level ($p = 0.0039$).   On two classes the two-ing rules are identical,
indicating use of the residual direction is advantageous.

The second test compares the {\sc fisher-res} and {\sc hhcart(g)}~\cite{W19} splits on 14 UCI problems
with more than two classes, with results listed in Table~\ref{T:multi}.   All other aspects of
both methods were as described herein.
Friedman tests did not reject the null hypothesis that {\sc fisher-res} and {\sc hhcart(g)} were
comparable on accuracy ($p = 0.109$), but did show {\sc fisher-res} produced smaller trees
($p = 0.001$).   

A comparison was also made with geometric decision tree ({\sc gdt})~\cite{Manwani12} on the problems
listed in Table~\ref{T:multi}.   {\sc Fisher-res} was more accurate on all 14 problems, showing
its superiority to {\sc gdt} on those problems.  It also yielded smaller trees on 11 problems.

{\sc Fisher} was also used to solve problems 13-26 using the {\sc ova} two-ing rule (most
numerous class versus the rest).   
{\sc Fisher-res}
was more accurate on 11 of these 14 problems, with a tie on a twelfth (Friedman $p = 0.0126$).   
Overall {\sc fisher-res} was more accurate on 22 of the 26 problems (plus one tie) 
than {\sc fisher} (Friedman $p = 10^{-4}$).   
These results show a statistically significant gain from the use of the residual direction and
maximum moment two-ing rule over the standard Fisher direction.   

The average gain in accuracy from using the both least squares residual regularization and the
maximum moment two-ing rule together across the 26 problems was 1.1 percentage points.
Both of these modifications are easily implemented, and computationally cheap, making them worthwhile.

Comparison with results for {\sc sa-dt} presented in~\cite{Bollwein24} on problems 2, 4, 6, 7, 10, 12, 14, 15 and 22-24
show {\sc fisher-res} was more accurate on seven of the eleven problems.   Similarly,
Comparison with the highest ranked method ({\sc jso}) from~\cite{Rivera24} using results
presented therein on problems 2-6, 11, 13-15, 18-20 shows {\sc fisher-res} was more accurate 
on nine from twelve.   Both these comparisons show {\sc fisher-res} is competitive.

The conjugate gradients least squares solution to~(\ref{F1}) yields the shortest least squares solution.
An alternative is to use the $QR$ factorization of $S$ to get the least squares solution.  This does
not usually yield the shortest least squares solution.   Comparison with conjugate gradients 
showed the $QR$ yields higher accuracy on 8 of the 26 problems, lower accuracy on 16, with
ties on two problems.   This is not statistically significant, but provides no evidence that the $QR$
is preferrable to conjugate gradients.

\begin{table}
\begin{center}
\caption{\it A comparison between {\sc hhcart(g)}~\cite{W19} and Fisher's decision tree using
	maximum moment two-ing and least squares regularization on multiclass problems.   }       \label{T:multi}		
\begin{tabular}{rcccccccc}   \hline
\multicolumn{5}{c}{$\;$} & \multicolumn{2}{c}{{\sc fisher-res}} & \multicolumn{2}{c}{{\sc hhcart(g)}}    \\   
& Data Set      & $p$ & $C$ & $N$   &  Accuracy          & Size    &   Accuracy         &    Size   \\  \hline   
13 & Iris                &  4  &  3  & 150   & ${\bf 97.1\pm0.9}$ & $3.4$   & $93.9\pm2.9$       & $5.1$ \\     
14 & Wine                & 13  &  3  & 178   & ${\bf 97.6\pm0.8}$ & $3.0$   & $95.1\pm1.5$       & $4.6$ \\     
15 & Balance             &  4  &  3  & 625   & ${\bf 90.2\pm1.1}$ & $11.4$  & $88.3\pm0.9$       & $12.6$ \\      
16 & Car                 &  6  &  4  & 1728  & $91.5\pm0.8$       & $56.5$  & ${\bf 93.3\pm0.8}$ & $45.0$ \\       
17 & Cleveland           & 13  &  5  & 297   & ${\bf 55.5\pm2.0}$ & $3.1$   & $55.4\pm1.3$       & $4.3$ \\       
18 & Glass               &  9  &  6  & 214   & $59.7\pm2.6$       & $12.8$  & ${\bf 64.4\pm2.4}$ & $15.8$ \\     
19 & Zoo                 & 16  &  7  & 101   & ${\bf 89.7\pm2.7}$ & $6.9$   & $89.4\pm1.9$       & $7.1$ \\     
20 & Ecoli               &  7  &  8  & 336   & ${\bf 85.1\pm1.4}$ & $6.8$   & $81.0\pm1.7$       & $9.3$ \\     
21 & Boston H. 3         & 13  &  3  & 506   & ${\bf 82.2\pm1.1}$ & $5.2$   & $80.5\pm1.4$       & $14.1$ \\     
22 & Landsat             & 36  &  6  & 4435  & $85.7\pm0.4$       & $13.0$  & ${\bf 86.0\pm0.4}$ & $44.8$ \\      
23 & Dermatology         & 34  &  6  & 358   & ${\bf 96.9\pm0.6}$ & $6.4$   & $95.6\pm0.8$       & $8.5$ \\      
24 & Wine qual. w.       & 11  &  7  & 4898  & $56.1\pm1.4$       & $217$   & ${\bf 58.3\pm0.8}$ & $529$ \\       
25 & Turkish music       & 50  &  4  & 400   & ${\bf 77.2\pm1.4}$ & $4.1$   & $67.3\pm2.7$       & $13.4$ \\      
26 & Letter              & 16  & 26  & 20000 & ${\bf 86.8\pm0.1}$ & $800$   & $83.9\pm0.3$       & $1106$ \\     
\hline   
\end{tabular}
\end{center}
\end{table}

\section{Conclusion}

Fisher's decision tree has been modified to solve multiclass problems using a computationally
cheap two-ing rule.    A least squares solution has been looked at for the case when 
the pooled variance matrix at a node is singular.   A second potential splitting hyperplane
using the least squares residual vector has been examined.   Numerical testing show the residual
split, in combination with the maximum moment two-ing rule lead to a statistically significant 
improvement to Fisher's decision tree.   These tests also show the proposed method is 
competitive with other methods. 

\vspace{0.2cm}

\noindent
{\bf Conflict of Interest:} The authors declare no conflict of interest.

\end{document}